\documentclass[sigconf]{acmart}

\copyrightyear{2027}
\acmYear{2027}
\setcopyright{cc}
\setcctype{by}
\acmConference[WSDM '27]{Proceedings of the Twentieth ACM International Conference on Web Search and Data Mining}{February 15--19, 2027}{Hong Kong, China}
\acmBooktitle{Proceedings of the Twentieth ACM International Conference on Web Search and Data Mining (WSDM '27), February 15--19, 2027, Hong Kong, China}
\acmDOI{10.1145/3862322.3874006}
\acmISBN{979-8-4007-3117-4/2027/02}

\usepackage{amsmath}
\usepackage{booktabs}
\usepackage{tikz}
\usetikzlibrary{arrows.meta,positioning,fit,calc}
\usepackage{orcidlink}
\newcommand{\RQ}[1]{\textbf{RQ#1}}

\begin{document}

\title{Auditable Adaptation of Foundation Models for Trustworthy Web Assistants}

\author{Ravi Ranjan\,\orcidlink{0009-0004-5790-3179}}
\orcid{0009-0004-5790-3179}
\email{rkuma031@fiu.edu}
\affiliation{%
\small
  \institution{Knight Foundation School of Computing and Information Sciences, Florida International University}
  \city{Miami}
  \state{Florida}
  \country{USA}
}

\author{Agoritsa Polyzou\,\orcidlink{0000-0001-8630-7131}}
\orcid{0000-0001-8630-7131}
\email{apolyzou@fiu.edu}
\affiliation{
\small
  \institution{Knight Foundation School of Computing and Information Sciences, Florida International University}
  \city{Miami}
  \state{Florida}
  \country{USA}}

\renewcommand{\shortauthors}{Ranjan and Polyzou}

\begin{abstract}
Foundation models powering web assistants continually adapt through
personalization, fine-tuning, quantization, and updates to retrieved
content. However, these changes can expose previously forgotten
information or reintroduce biases that earlier interventions addressed.
This paper investigates how to detect, repair, and evaluate
such failures as models evolve. Building on completed work in
privacy auditing, selective unlearning, and retrieval-based bias
correction, we propose a four-stage update gate that detects and
localizes risks, selectively repairs affected components, stress-tests
the repairs under subsequent updates, and re-evaluates the assistant
before release. We study this framework through an educational web
assistant that uses Professor-Style Reinforcement-based Style
Adaptation (PERSA) to personalize programming feedback. Our proposed
evaluation protocol examines whether all previous erasure and fairness
corrections remain effective across successive updates while preserving
feedback quality.
\end{abstract}


\keywords{Machine unlearning, Privacy auditing, Web assistants\\ This version includes additional material in the appendix.}

\maketitle

%% =====================================================================
\section{Introduction}
%% =====================================================================
Conversational search, recommendation assistants, and online-learning
tools now place a continually updated foundation model between users
and web content. Consider a university platform that adapts a language
model to write programming feedback in each instructor's voice from
graded submissions~\cite{ranjan2026persa}, grounds the feedback in
course material through retrieval, serves the
model in 4-bit precision, and re-tunes it every term. A student who
withdraws consent and invokes the right to erasure~\cite{gdpr2016}
expects two things to happen. Their submissions must leave the
retrieval index, which is a database operation, and they must stop
influencing the model's parameters, which is not. The platform then
needs evidence that the deletion worked, that feedback for other
students did not degrade, and that neither the deletion nor next term's
update reintroduced biased feedback.

Current practice checks each property once, on one checkpoint. Yet
benign fine-tuning can undo safety alignment~\cite{qi2024fine},
quantization can recover knowledge that unlearning appeared to
remove~\cite{zhang2025catastrophic}, and localized components are not
always the ones worth editing~\cite{hase2023does}. Exact unlearning by
retraining on data shards~\cite{bourtoule2021machine,chen2022recommendation}
does not scale to foundation models that receive deletion requests
continuously. The open problem is longitudinal: once a trust failure is
repaired, does the repair survive the next update, and how would an
operator know?

\textbf{Thesis.} A trust property should be attached to a model
together with the transformations it is likely to undergo. Adaptation
leaves measurable signatures in gradients and representations; these
signatures can localize where to intervene; and a repair is credible
only if target risk stays low and useful behavior is preserved
\emph{after} further change. We study three questions.
\RQ{1} (\emph{detect and localize}): which internal and observable
signals reveal adaptation-induced privacy and behavioral risks, under
what access assumptions?
\RQ{2} (\emph{selective repair}): which components can be changed to
reduce a target risk while preserving retained utility?
\RQ{3} (\emph{persistence}): under which realistic updates does a
repair hold, and when does the risk re-emerge?

This paper formulates assistant maintenance as gated updates
(\S\ref{sec:formulation}), unifies the completed studies under three
mechanisms (\S\ref{sec:foundations}), composes them into an
architecture (\S\ref{sec:architecture}), and specifies the evaluation
that will test the thesis (\S\ref{sec:evaluation}).

%% =====================================================================
\section{Problem Formulation}\label{sec:formulation}
%% =====================================================================
Let $\theta_k$ be the released model after round $k$ and $X_k$ the
retrieval index. Round $k{+}1$ applies an adaptation operator
$\mathcal{A}$ (personalization, re-tuning on new data) to obtain
$\theta'_k=\mathcal{A}(\theta_k,D_k,\psi)$ and processes a batch of
requests $E_k$ (erasures, reported bias). Each request
$e\in E_k$ removes its documents from $X_k$ and defines a target risk
$R_e$, such as membership advantage on the erased items, their verbatim
recall, or a bias score on an affected group. An intervention
$\mathcal{I}$ yields $\theta^\star=\mathcal{I}(\theta'_k,E_k)$. Let
$\mathcal{L}_k=E_1\cup\dots\cup E_k$ be the ledger of all requests
honored so far and $\mathcal{S}$ a set of plausible post-release
transformations: low-bit quantization, relearning on related data,
further fine-tuning, paraphrased prompts, and index refresh. The update
is released only if it solves
\begin{equation}
\begin{aligned}
\min_{\mathcal{I}}\ \ & \max_{e\in\mathcal{L}_k}\ \max_{s\in\mathcal{S}}\
  R_e\big(s(\theta^\star)\big)\\
\text{s.t.}\ \ & \min_{s\in\mathcal{S}} U\big(s(\theta^\star);D_r\big)\ge\tau,
\qquad C(\mathcal{I})\le B,
\end{aligned}
\label{eq:objective}
\end{equation}
where $U$ is utility on retained data $D_r$ and $C$ is cost.
Checkpoint evaluation is the special case $\mathcal{S}=\{\mathrm{id}\}$,
$\mathcal{L}_k=E_k$. Taking the maximum over the whole ledger means an
update must not regress any \emph{earlier} erasure or fairness repair,
a form of regression testing for trust. The persistence gap
$\Delta_e(s)=R_e(s(\theta^\star))-R_e(\theta^\star)$ makes ``the fix was
undone by quantization'' measurable, and each release emits an
\emph{audit record} $(R,U,C,\max_s\Delta)$ that operators can compare
across rounds.

%% =====================================================================
\section{Completed Foundations}\label{sec:foundations}
\begin{figure}[b!]
\vspace{-0.2cm}
  \centering
  \includegraphics[width=\linewidth]{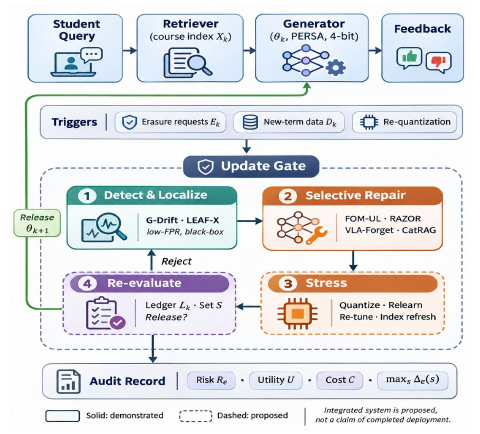}
  \vspace{-0.1cm}
\caption{Architecture of an auditable web assistant. Every model change
passes a four-stage update gate before release. Upright method names
are completed work. The gate checks every request in the ledger, not
only the newest one.}
\Description{Serving path at top: student query, retriever over course
index, and PERSA-personalized generator. Below, update triggers feed an
update gate with four stages in a cycle: detect and localize (G-Drift,
LEAF-X), selective repair (FOM-UL, RAZOR, VLA-Forget, CatRAG), stress
(quantization, relearning, re-tuning, index refresh), and re-evaluate.
The gate releases the next model to the generator and writes an audit
record.}
  \label{fig:arch}
  \vspace{-0.4cm}
\end{figure}

%% =====================================================================
The completed studies span language, vision, speech, and embodied
models, but they reuse three mechanisms. Each maps to one stage of the
update gate in Fig.~\ref{fig:arch}.

\textbf{M1: Perturbation-response auditing (RQ1).} Passive output
statistics are weak evidence of memorization: loss- and
likelihood-based membership attacks on LLMs are often near chance when
members and non-members share a distribution~\cite{duan2024membership}.
G-Drift~\cite{ranjan2026gdrift} instead applies one controlled
gradient-ascent step to a candidate example and measures how its loss,
logits, and hidden states move. Training members drift less, and more
coherently, than unseen examples. A logistic classifier on these drift
features reaches ROC-AUC between 0.90 and 1.00 on Llama-3.2-1B,
Gemma-3-4B, and GPT-Neo-2.7B over WikiMIA, World Facts, and Real
Authors, exceeding the strongest baseline, Min-$k$\% (0.82--0.90), in
eight of nine settings and tying it in the ninth. The principle that a
model's \emph{response to a controlled perturbation} reveals what its
outputs hide carries through the dissertation. LEAF-X~\cite{ranjan2026leafx}
is the localization counterpart for speech transformers: it weights
attention heads by entropy, aggregates evidence across layers, and
re-weights layers by how much ablating them hurts the prediction, a
causal check against misleading localization~\cite{hase2023does}.

\textbf{M2: Ratio-guided selective repair (RQ2).} Our unlearning methods
score each component by its influence on the data to forget relative
to the data to retain, edit only the top-ranked components, and add the
next one only if the forgetting target is unmet.
RAZOR~\cite{ranjan2026razor} applies this to layers and attention heads
of CLIP, Stable Diffusion, and LLaVA. On LLaVA-1.6-8B identity
forgetting, forget accuracy falls from 97.3\% to 2.2\% while GQA
accuracy is unchanged (60.5 vs.\ 60.2), though MME perception drops, a
cost the protocol must track; a Stable Diffusion edit takes 78\,s versus
6{,}163\,s for ESD. FOM-UL~\cite{ranjan2026fomul}
ranks LLM layers by a forget-to-retain gradient ratio and, on
Llama-2-7B, trains about 7M parameters instead of the full model; it is
evaluated on TOFU, KnowUnDo, and MUSE against six baselines. VLA-Forget~\cite{ranjan2026vlaforget} handles
vision-language-action policies, where an unwanted behavior spans the
visual encoder, projector, and action decoder, through staged edits of
all three; relative to strong baselines it improves forgetting efficacy
by 10\%, perceptual specificity by 22\%, and retention of reasoning
and task success by 9\%.

\textbf{M3: Grounded, structure-preserving correction.} Not every
repair should need to change model weights. CatRAG~\cite{ranjan2026catrag}, a Best
Paper Nominee at IJCNN 2026, combines a functor-guided projection that
suppresses bias-associated embedding directions while preserving
semantic structure with retrieval that grounds answers in balanced
evidence. On BBQ with Llama-3, GPT-OSS, and
Gemma-3, it raises accuracy by up to 37 points over the base models,
about two points above the strongest debiasing baseline, and lowers
bias scores from 0.5--0.7 to near zero. Because its fairness depends
partly on the index, index refresh belongs in $\mathcal{S}$.

\textbf{First evidence on persistence (RQ3).} Three completed studies already
stress repairs after release. Under 8- and 4-bit post-training
quantization of Llama-3.2-1B on TOFU, FOM-UL's verbatim memorization
score (2.04 and 2.44) stays far below gradient ascent (5.32 and 5.94)
and on par with the strongest baseline, SURE+NPO; under adversarial extraction prompts it leaks
11.6\% versus 16.5\% for SURE+NPO and 19.8\% for LUNAR. RAZOR's CLIP
forgetting and retention scores move by about one point after
quantization, and VLA-Forget reduces post-quantization recovery of
forgotten behavior by 55\%. These results cover one transformation and
one checkpoint, not repeated personalization or retrieval updates;
that is the gap the remaining work closes.

\textbf{The adaptation operator.} PERSA~\cite{ranjan2026persa}
instantiates $\mathcal{A}$. It personalizes feedback to an
instructor's style through supervised fine-tuning, a Bradley--Terry
reward model, and KL-regularized PPO, training LoRA adapters only in
the top four transformer blocks. On instructor-written programming
feedback, style alignment rises from 34.8\% to 96.2\% on
Llama-3.2-3B (20.0\% to 99.0\% on Gemma-2-2B) while diagnostic
correctness stays at 100\%. Because PERSA updates the upper layers that
selective unlearning often targets, it is a realistic test of whether
personalization disturbs earlier repairs.

%% =====================================================================
\section{From Methods to a Trustworthy Web Assistant}\label{sec:architecture}
%% =====================================================================

In Fig.~\ref{fig:arch}, a retrieval-augmented assistant with a
PERSA-personalized generator serves users. Every change to the model or
index (erasures, new teaching data, a new serving precision) passes an
update gate (four stage filters) before reaching production. 
\textbf{Two layers of deletion.} An erasure is executed twice. Removing
the student's documents from $X_k$ stops retrieval but does nothing
about trained parameters. At the parameter layer, stage~1 tests with
G-Drift-style drift features whether the erased items still behave
like training members and, with causally checked localization,
proposes which layers carry them; stage~2 applies FOM-UL there (RAZOR
or VLA-Forget for multimodal or embodied assistants). Fairness reports
take a different route: CatRAG corrects them through the projection and
the retrieved evidence, without editing weights. Stages~3--4 stress the
candidate and evaluate Eq.~\eqref{eq:objective} over the whole ledger;
Table~\ref{tab:status} lists the evidence behind each capability.

\begin{table}[t]
\caption{Trust capabilities: evidence and open work.}
\label{tab:status}
\footnotesize
\setlength{\tabcolsep}{3pt}
\begin{tabular}{@{}lll@{}}
\toprule
Capability & Demonstrated & Proposed / open \\
\midrule
Privacy audit & G-Drift, AUC 0.90--1.00 & low-FPR, gradient-free audits \\
Unlearning & FOM-UL, RAZOR selective edits & erasure across rounds \\
Reliability & retained utility; PERSA CA 100\% & utility under every $s\in\mathcal{S}$ \\
Fairness & CatRAG, BBQ bias near zero & index refresh, ranking \\
Safety & VLA-Forget action unlearning & agent safety repair (ongoing) \\
Persistence & 8/4-bit quantization & relearning, re-tuning, refresh \\
\bottomrule
\end{tabular}
\end{table}

\textbf{Deployment challenges.} (i) \emph{Access:} G-Drift needs
gradients, which the operator has but an external auditor lacks; work
under review studies confidence-only signals for vision models and
update-level signals in federated training. (ii) \emph{Cost:} requests
are batched per round. (iii) \emph{Ground truth:} retraining without erased data is affordable
only at small scale, so distribution-matched non-members serve as the
scalable reference~\cite{duan2024membership}. (iv) \emph{Interference:}
PERSA's adapters and FOM-UL's selected layers can overlap, so the next
personalization round may overwrite a repair.

%% =====================================================================
\section{Evaluation Protocol and Roadmap}\label{sec:evaluation}
%% =====================================================================
\textbf{Testbed.} The PERSA assistant runs for $K$ simulated terms on
public data (APPS-style instructor feedback, PyFiXV, CodeReviewQA) and
synthetic student records, never private student data. Each term adds
teaching data, samples erasure requests, and injects bias probes; the
gate runs after every round.
\textbf{Metrics.} Privacy: membership advantage and TPR at 1\% FPR, the
operating point recommended by~\cite{carlini2022membership}.
Forgetting: verbatim and knowledge recall of erased items. Utility:
diagnostic correctness and style alignment. Retrieval: Recall@$k$ and
nDCG@$k$ after index refresh. Fairness: BBQ-style
bias score and group gaps in feedback quality. Cost: GPU time and
parameters edited. Persistence: $\max_{s}\Delta_e(s)$ over the ledger.
\textbf{Controls.} Full-model unlearning baselines, random-component
edits of equal size, and retraining references where affordable;
members and non-members are distribution-matched, with multiple seeds
and confidence intervals.
\textbf{Hypotheses.} H1: concentrated edits survive rounding better than
diffuse ones, but are \emph{more} vulnerable to relearning when later
personalization updates the same layers. H2: ledger audits catch
regressions that newest-request audits miss. H3:
fairness corrections grounded in retrieval degrade under index refresh
unless the evidence pool is rebalanced.

% Commenting timeline due to lack of space.
% \textbf{Timeline.} The dissertation proposal was defended in May 2026.
% Spring 2027 completes the auditing extensions and summer 2027 the
% persistence benchmark and dissertation. The work does not claim exact
% deletion or legal compliance; it seeks measurable, attack-aware evidence
% that privacy, fairness, and forgetting hold as an assistant changes.

\textbf{Open questions.} Should persistence be judged by the worst case
over $\mathcal{S}$ or by expected risk under update distributions
estimated from logs? Which deletion and update traces from web services
can be shared without creating new privacy risk?

\begin{acks}
Supported in part by the FIU University Graduate School Doctoral
Evidence Acquisition (DEA) Fellowship.
\end{acks}

\bibliographystyle{ACM-Reference-Format}
\bibliography{ref,ref_lit}

\clearpage

\appendix

%% =====================================================================

\section{Literature Review: Trustworthy Web Assistants}\label{app:littree}
%% =====================================================================

\begin{figure*}[t]
  \includegraphics[width=\linewidth,height=0.99\textheight,keepaspectratio]{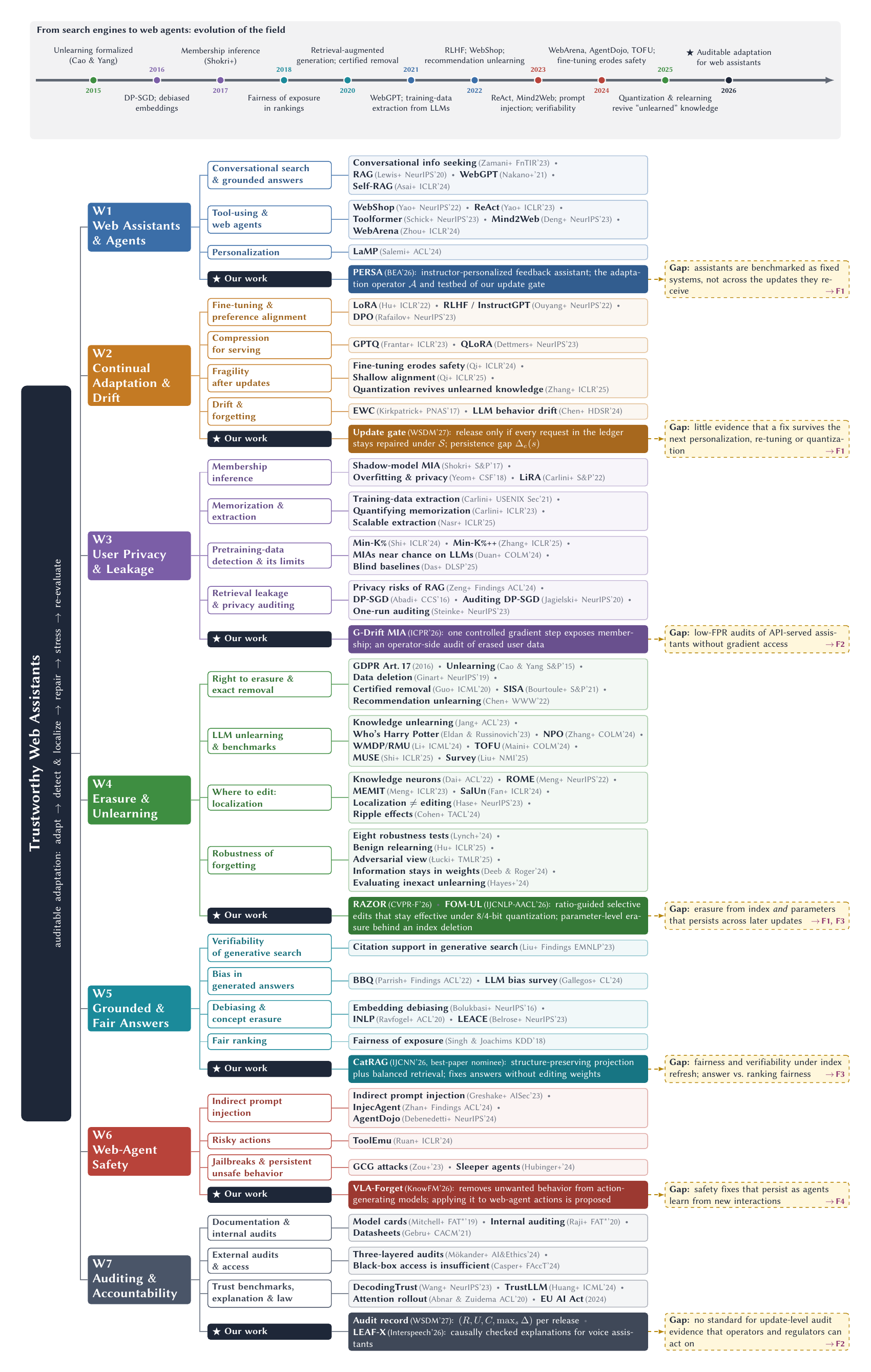}
  \caption{Literature tree for trustworthy web assistants. Themes W1--W7
  follow an assistant's lifecycle; each ends with our completed work
  ($\bigstar$) and the open gap it leaves, which motivates directions F1--F4.}
  \Description{A horizontal tree rooted at Trustworthy Web Assistants with
  seven colored themes: web assistants and agents, continual adaptation and
  drift, user privacy and leakage, erasure and unlearning, grounded and fair
  answers, web-agent safety, and auditing and accountability. Each theme
  lists subtopics with representative papers, a dark node for our completed
  work, and a dashed node for the open gap. A 2015--2026 timeline sits above
  the tree and four proposed directions sit below it.}
  \label{fig:littree}
\end{figure*}

\subsection{Mini-Survey}
Fig.~\ref{fig:littree} maps the literature onto the assistant of
Fig.~\ref{fig:arch}. Its seven themes follow the assistant's lifecycle,
from serving to the update gate, and each ends with our completed work
and the gap it leaves.
\textbf{Web assistants and agents (W1).} Conversational
search~\cite{zamani2023conversational} and retrieval-augmented
generation~\cite{lewis2020retrieval,asai2024selfrag} turned search
engines into answer engines; browser-assisted question
answering~\cite{nakano2021webgpt} and tool-using
agents~\cite{yao2023react,schick2023toolformer} extended them to actions,
now benchmarked on realistic
websites~\cite{yao2022webshop,deng2023mind2web,zhou2024webarena}.
Personalization~\cite{salemi2024lamp,ranjan2026persa} adapts them to each
user. These benchmarks evaluate a fixed system, whereas a deployed
assistant keeps changing.
\textbf{Continual adaptation (W2).} Assistants are updated through
parameter-efficient and preference
tuning~\cite{hu2022lora,ouyang2022training,rafailov2023direct} and served
in low precision~\cite{frantar2023gptq,dettmers2023qlora}. Each step can
undo earlier properties~\cite{qi2024fine,qi2025safety,zhang2025catastrophic},
and served models drift over time~\cite{chen2024chatgpt}, echoing
catastrophic forgetting~\cite{kirkpatrick2017overcoming}.
\textbf{User privacy (W3).} Membership
inference~\cite{shokri2017membership,yeom2018privacy,carlini2022membership}
and extraction
attacks~\cite{carlini2021extracting,carlini2023quantifying,nasr2025scalable}
show that models retain training text, and retrieval opens a second
leakage channel through the index~\cite{zeng2024good}. LLM-specific
detectors~\cite{shi2024detecting,zhang2025minkpp} are unreliable when
members and non-members differ in
distribution~\cite{duan2024membership,das2025blind}, and formal audits
remain tied to differential
privacy~\cite{abadi2016deep,jagielski2020auditing,steinke2023privacy}.
G-Drift~\cite{ranjan2026gdrift} gives an operator a white-box audit of its
own model.
\textbf{Erasure (W4).} The right to erasure~\cite{gdpr2016} motivated
exact removal~\cite{cao2015towards,ginart2019making,guo2020certified,bourtoule2021machine},
including in recommenders~\cite{chen2022recommendation}. LLM
unlearning~\cite{jang2023knowledge,eldan2023whos,zhang2024negative,li2024wmdp}
now has benchmarks~\cite{maini2024tofu,shi2025muse} and a
survey~\cite{liu2025rethinking}. Localization
methods~\cite{dai2022knowledge,meng2022locating,meng2023mass,fan2024salun}
suggest where to edit, although localization and successful editing can
disagree~\cite{hase2023does,cohen2024evaluating}. Erased knowledge often
returns through relearning or
probing~\cite{lynch2024eight,hu2025unlearning,lucki2025adversarial,deeb2024unlearning,hayes2025inexact};
RAZOR and FOM-UL~\cite{ranjan2026razor,ranjan2026fomul} answer with
selective edits tested under quantization.
\textbf{Grounded and fair answers (W5).} Generative search engines
frequently make statements that their citations do not
support~\cite{liu2023evaluating}. Bias
benchmarks~\cite{parrish2022bbq,gallegos2024bias} and concept
erasure~\cite{bolukbasi2016man,ravfogel2020null,belrose2023leace} address
unfair answers, while fair ranking concerns the exposure of the documents
shown~\cite{singh2018fairness}. CatRAG~\cite{ranjan2026catrag} combines a
structure-preserving projection with balanced retrieval.
\textbf{Web-agent safety (W6).} Retrieved pages and tool outputs can
carry indirect prompt
injections~\cite{greshake2023not,zhan2024injecagent,debenedetti2024agentdojo},
agents can take risky actions~\cite{ruan2024identifying}, adversarial
suffixes transfer across aligned models~\cite{zou2023universal}, and
unsafe behavior can persist through safety
training~\cite{hubinger2024sleeper}. VLA-Forget~\cite{ranjan2026vlaforget}
removes unwanted behavior from action-generating models; applying
action-level unlearning to web agents remains open.
\textbf{Auditing and accountability (W7).} Documentation and audit
frameworks~\cite{mitchell2019model,raji2020closing,gebru2021datasheets,mokander2024auditing}
and trust benchmarks~\cite{wang2023decodingtrust,huang2024trustllm}
mostly assess a fixed model; black-box access limits external
audits~\cite{casper2024black}, and the EU AI Act requires post-market
monitoring of high-risk systems~\cite{euaiact2024}. Causally checked
explanations~\cite{abnar2020quantifying,ranjan2026leafx} and our
per-release audit record turn each update into inspectable evidence.
Across themes the shared gap is longitudinal: methods are evaluated on
one checkpoint, not across the updates a web assistant receives.

\paragraph{Beyond model-level trustworthiness.}
Trustworthy web assistants also depend on the evidence they retrieve,
the decisions they make, and their deployment environment.
Functor-based debiasing and retrieval-augmented generation (RAG)
offer complementary approaches to mitigating
bias~\cite{ranjan2026position}, while SafeCommit examines when
memory-grounded agents can safely execute
actions~\cite{akewar2026safecommit}.
DePICT identifies which contextual information influences
downstream decisions~\cite{grover2026depict}, and research on
embodied foundation models highlights the interplay between
resource constraints, latency, and safe
deployment~\cite{grover2026embodied}.
Together, these perspectives motivate post-deployment auditing
of whether privacy, fairness, and agent safety persist across
model updates and retrieval index changes.

\subsection{Future Directions}
\textbf{F1: Persistent erasure.} Regression tests that every honored
deletion request still holds after each personalization, re-tuning, and
quantization round.
\textbf{F2: Black-box post-deployment auditing.} Low-FPR audits of
API-served assistants from outputs or confidences, reported as
update-level audit records.
\textbf{F3: Retrieval-aware trust.} Joint index- and parameter-level
deletion, with fair and verifiable answers that hold when the index is
refreshed.
\textbf{F4: Persistent safety for web agents.} Action-level unlearning of
unsafe browsing and tool actions, and injection defenses that survive
further training.

\end{document}